%% file: main.tex
\documentclass{esannV2}
\usepackage{graphicx}
\usepackage[latin1]{inputenc}
\usepackage{amssymb,amsmath,array}
\usepackage{booktabs}
\ifdefined\pdfpagewidth \pdfpagewidth=210mm \pdfpageheight=297mm \fi

\input{numbers}

\newtheorem{proposition}{Proposition}
\makeatletter
\newcommand{\runin}{\@startsection{paragraph}{4}{\z@}%
  {.8ex \@plus .4ex \@minus .2ex}{-1em}{\normalfont\normalsize\bfseries}}
\makeatother
\newcommand{\CE}{\mathrm{CE}}
\newcommand{\KD}{\mathrm{KD}}
\newcommand{\Iloc}{I_{\mathrm{loc}}}
\newcommand{\Iglob}{I_{\mathrm{glob}}}
\newcommand{\Gloc}{\Gamma_{\mathrm{loc}}}
\newcommand{\Gglob}{\Gamma_{\mathrm{glob}}}
\newcommand{\Ccap}{C_{\mathrm{cap}}}
\newcommand{\Cbud}{C_{\mathrm{bud}}}
\begin{document}
\title{On the interaction of knowledge distillation and network growth}

\author{Elie Saad, Ivan Kharkov, and St\'ephane Rivaud
%
\thanks{The authors are members of the TAU team (Inria, LISN).}
%
\vspace{.3cm}\\
%
Universit\'e Paris-Saclay, Inria, \\
Laboratoire Interdisciplinaire des Sciences du Num\'erique, 91405, Orsay, France
}

\maketitle

\begin{abstract}
Growing a neural network during training by adding neurons or layers can incur an accuracy penalty compared to training the larger network directly. We study whether knowledge distillation mitigates this penalty, and whether its benefit is specific to growth. We formalize two difference-in-differences estimands of the interaction between the two and show that they are confounded by the dependence of the distillation gain on student capacity and training budget. With matched controls on wide residual networks and CIFAR-100 at two scales, the growth-specific interaction remains below one accuracy point. At the small scale, distillation approximately halves the growth penalty, in part through the budget term; at the larger scale, a smaller, growth-specific reduction remains for width growth, with the opposite tendency for depth growth.
\end{abstract}

\section{Introduction}\label{sec:intro}
Network growth enlarges a seed architecture into a target architecture during training, by adding units or layers and initializing the target from the seed~\cite{evci2022gradmax,verbockhaven2024growing,douka2025growth}, to save training cost~\cite{douka2025growth,yuan2023accelerated}. Even with a function-preserving initialization~\cite{chen2016net2net}, the grown network can end up less accurate than the target trained directly~\cite{evci2022gradmax,fu2023triple}, although dedicated schemes report parity~\cite{yuan2023accelerated}. At equal training cost (matched compute), this gap is the growth penalty.

Knowledge Distillation (KD) trains a network, the student, to match the labels and the softened outputs of a trained teacher network~\cite{hinton2015distilling}. Its gain over cross-entropy training, the distillation gain, depends on student capacity~\cite{cho2019efficacy,mirzadeh2020improved} and training budget~\cite{busbridge2025scaling}. A grown network has more capacity than its seed and less training at the target architecture than direct training. We ask whether distillation benefits a network because it has grown, beyond its benefit for a comparable network that has not.

Prior work has combined KD and growth. TripLe~\cite{fu2023triple} scales a small pretrained vision transformer into a larger one, with and without a fixed teacher. It reports the four combinations of growth and distillation, but does not examine their interaction. Ren et al.~\cite{ren2026normplacement} grow a language model to study the placement of its normalization layers; every condition uses distillation, so the contribution of the teacher cannot be isolated. To our knowledge, no study estimates this interaction with replication or separates it from the other effects of a teacher.
\looseness=-1

We formalize the interaction over a window after growth and over complete runs, and show that each natural estimand is the sum of a growth-specific term, defined against the target trained directly, and a term due to the capacity or budget dependence of the distillation gain, which a capacity-matched or a budget-matched control removes (Section~\ref{sec:formulation}). On wide residual networks and CIFAR-100 at two scales, the growth-specific interaction remains below one accuracy point. The growth penalty is positive in every condition; distillation approximately halves it at the small scale, in part through the budget term, and reduces it at the larger scale for width growth only (Section~\ref{sec:results}).

\section{Problem formulation}\label{sec:formulation}
\runin{Setting.}
Let $f_\theta$, $\theta\in\Theta_a$, denote the networks of an architecture $a$. A student is trained by stochastic gradient descent, either by cross-entropy training on hard labels (CE), with the objective $\mathcal{L}_{\CE}$, or by knowledge distillation (KD) from a fixed teacher $g$, with the objective of~\cite{hinton2015distilling} 
\[
\mathcal{L}_{\KD}(\theta)=(1-\alpha)\,\mathcal{L}_{\CE}(\theta) +\alpha T^{2}\,\mathbb{E}\bigl[\mathrm{KL}\bigl(\sigma(g(x)/T)\,\big\|\, \sigma(f_\theta(x)/T)\bigr)\bigr],
\]
where the expectation is over the training inputs $x$, $\sigma$ is the softmax, $T$ the temperature and $\alpha\in(0,1)$ the weight of the distillation term; $s\in\{\CE,\KD\}$ denotes the training signal. A run of \emph{training budget} $b\in(0,1]$ performs $bN$ updates with a complete learning-rate schedule, $N$ being the length of a reference run; time $t\in[0,1]$ is counted in fractions of $N$.

\runin{Growth.}
Let $a_0\subset a_1$ be a \emph{seed} and a \emph{target} architecture, $a_1$ having more units per layer (width growth) or more residual blocks (depth growth). A growth operator $G:\Theta_{a_0}\to\Theta_{a_1}$, which initializes the parameters of $a_1$ from those of $a_0$, is function-preserving if $f_{G(\theta)}=f_\theta$ for all $\theta$~\cite{chen2016net2net}. A \emph{grown run} trains $a_0$ up to $t_g$, applies $G$, and trains $a_1$ until $t=1$, with one signal throughout. In floating-point operations of the student alone, without those of the teacher, it costs as much as the direct training of $a_1$ with a budget $b_G<1$ (\emph{matched compute}). $A_s(b)$ is the expected test accuracy of the direct training of $a_1$ with signal $s$ and budget $b$, $A_{G,s}$ that of the grown run, and $\Delta(b)=A_{\KD}(b)-A_{\CE}(b)$ and $\Delta_G=A_{G,\KD}-A_{G,\CE}$ their \emph{distillation gains}. We ask whether distillation benefits a network \emph{because it has grown}, beyond its benefit for a comparable network that has not.

\runin{Local interaction.}
A checkpoint of $a_0$ trained with signal $s_0$ up to $t_g$ continues over $[t_g,t_g+w]$ with either signal, both with and without growth. Let $\delta_0$ and $\delta_G$ be the distillation gains, in expected test accuracy averaged over this window, of the network kept at $a_0$ and of the grown network, and $\delta_1$ that of a network of architecture $a_1$ trained with $s_0$ from random initialization up to $t_g$ and continued likewise. The natural estimand of an interaction is the difference-in-differences $\Iloc=\delta_G-\delta_0$.

\begin{proposition}[Confounding by capacity]\label{prop:capacity}
$\Iloc=\Gloc+\Ccap$ with $\Gloc=\delta_G-\delta_1$ and $\Ccap=\delta_1-\delta_0$. In particular, if $\Gloc=0$, then $\Iloc=\Ccap$, which is non-zero whenever the distillation gain depends on capacity.
\end{proposition}

$\Ccap$, the \emph{capacity term}, compares two never-grown networks and is non-zero when the gain depends on student capacity~\cite{cho2019efficacy,mirzadeh2020improved}. $\Gloc$, the \emph{growth-specific local interaction}, compares two networks of architecture $a_1$, at the same point of the schedule, that differ only in their history before $t_g$, and therefore also in their accuracy at $t_g$; it requires the \emph{capacity-matched control} $\delta_1$.

\runin{Global interaction.}
The \emph{growth penalty} under signal $s$ is $\pi_s=A_s(b_G)-A_{G,s}$, the accuracy gap to direct training at matched compute, and the natural estimand of an interaction is the difference-in-differences $\Iglob=\pi_{\CE}-\pi_{\KD}=\Delta_G-\Delta(b_G)$. We assume that $A_s$ is continuous, strictly increasing and attains $A_{G,s}$, and define the \emph{equivalent budget} of the grown run under signal $s$ as $\tilde b_s=A_s^{-1}(A_{G,s})$, the budget with which direct training of $a_1$ reaches the accuracy of the grown run. A grown run with a penalty has $\tilde b_s<b_G$, and $b_G-\tilde b_s$ is this penalty in units of training budget.

\begin{proposition}[Confounding by training budget]\label{prop:budget}
$\Iglob=\Gglob+\Cbud$ with $\Gglob=\Delta_G-\Delta(\tilde b_{\CE})$ and $\Cbud=\Delta(\tilde b_{\CE})-\Delta(b_G)$. Moreover, $\Gglob=A_{G,\KD}-A_{\KD}(\tilde b_{\CE})$, which is positive if and only if $\tilde b_{\KD}>\tilde b_{\CE}$. If $\tilde b_{\KD}=\tilde b_{\CE}$, then $\Iglob=\Cbud$, which is positive whenever $\pi_{\CE}>0$ and $\Delta$ is strictly decreasing on $[\tilde b_{\CE},b_G]$.
\end{proposition}

{\emergencystretch=3em
\noindent\emph{Proof.} Substituting $A_{G,s}=A_s(\tilde b_s)$ gives $\Gglob=A_{\KD}(\tilde b_{\KD})-A_{\KD}(\tilde b_{\CE})$; the rest follows from the strict monotonicity of $A_s$.\hfill$\square$\par}

\smallskip
$\Cbud$, the \emph{budget term}, is positive when growth has a penalty and the distillation gain decreases with the budget, as suggested by~\cite{cho2019efficacy,busbridge2025scaling}, and it vanishes when the gain does not depend on the budget. $\Gglob$, the \emph{growth-specific global interaction}, requires the \emph{budget-matched control} $A_{\KD}(\tilde b_{\CE})$. With the control at $\tilde b_{\KD}$ instead, $\Gglob'=\Delta_G-\Delta(\tilde b_{\KD})=A_{\CE}(\tilde b_{\KD})-A_{G,\CE}$; the sign condition is unchanged and $|\Gglob|\le|\Gglob'|$ when the gain decreases with the budget, so that $\Gglob$ is the conservative choice.

\runin{Hypotheses.}
Whether distillation benefits a network because it has grown translates into three hypotheses. H1 ($\Gloc\neq0$): shortly after growth, the distillation gain of a grown network differs from that of a never-grown network of the same architecture. H2 ($\Iglob>0$): at matched compute, distillation reduces the growth penalty. H3 ($\Gglob>0$): this reduction exceeds what the budget dependence of the distillation gain produces, that is, the equivalent budget of the grown run is larger under distillation. H1 and H3 assert an interaction that is specific to growth; H2 does not, since by Proposition~\ref{prop:budget} it can hold with $\Gglob=0$.

\section{Experimental setup}\label{sec:protocol}
\runin{Data, networks and training.}
We use CIFAR-100~\cite{krizhevsky2009learning} and wide residual networks WRN-$d$-$k$ of depth $d$ and widening factor $k$~\cite{zagoruyko2016wide}, at two scales. At the small scale, the teacher is a WRN-16-1 (0.18\,M parameters, \TTeacherAcc\,\% test accuracy), the target is a WRN-16-0.6 (67\,k), and the seeds are a WRN-16-0.4 (width growth) and a WRN-10-0.6 (depth growth) of 32\,k each, with 100 epochs. At the larger scale, these are a WRN-40-2 (2.26\,M, \GTeacherAcc\,\%), a WRN-16-2 (0.70\,M), a WRN-16-1.33, and a WRN-10-2 (0.32\,M each), with 200 epochs. We train with SGD (Nesterov momentum 0.9, batch size 128, weight decay $5\times10^{-4}$, learning rate 0.1 with cosine decay) and random crops and flips, with \TNlocalW{} runs per condition. For KD, $(T,\alpha)=(2,0.9)$ at the small scale and $(T,\alpha)=(8,0.5)$ at the larger scale, except $T=2$ for the never-grown seed; these values were tuned by grid search on the test accuracy of each architecture trained directly.
\looseness=-1

\runin{Growth.}
Growth occurs once at $t_g=0.4$. For width growth, the default initialization gives new units random incoming and zero outgoing weights (function-preserving); we also evaluate random new units (not function-preserving) and Net2Net~\cite{chen2016net2net} with an even split, with the symmetry-breaking noise introduced by its authors (standard deviation $10^{-3}$; also $10^{-2}$ at the small scale), and with an asymmetric split (0.6/0.4). For depth growth, new residual blocks are initialized as the identity. Existing parameters retain their optimizer state, as in~\cite{fu2023triple}; new ones start without momentum, with a learning-rate warm-up of 200 updates.

\runin{Estimation.}
We set $w=0.2$ and estimate $\delta_0$, $\delta_G$ and $\delta_1$ by window means of the per-epoch test accuracy, with $s_0=\CE$ (also $s_0=\KD$ at the small scale). $\Gloc$ is given with a Welch interval and tested for equivalence to zero by two one-sided tests~\cite{lakens2017equivalence} with a margin $\varepsilon$ of one accuracy point. $A_s$ is estimated by monotone piecewise-linear interpolation of direct training at budgets 0.33, 0.5, 0.66, 0.8 and 1, extrapolated linearly below the lowest budget, which gives $A_s(b_G)$ and $\tilde b_s$. $\Iglob$, $\Cbud$ and $\Gglob$ have percentile bootstrap intervals over runs, and their tests are corrected with Holm's procedure over width and depth growth.

\section{Results}\label{sec:results}
\begin{figure}[t]
\centering
\includegraphics[width=\textwidth]{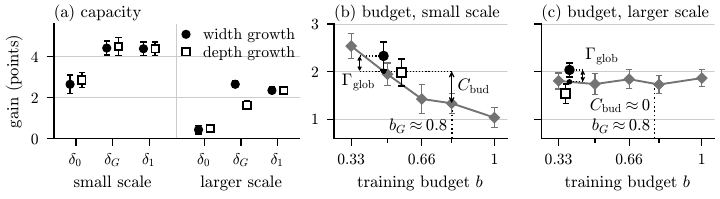}
\caption{Distillation gain (means, 95\,\% intervals): (a)~over the window after growth; (b,\,c)~for direct training of $a_1$ against the budget, with grown runs at $\tilde b_{\CE}$ (circle: width, square: depth) and $b_G$ dotted.}\label{fig:confounds}
\end{figure}

\begin{table}[t]
\centering
\input{table1}
\caption{Estimates in accuracy points (95\,\% intervals) for the default initializations: zero outgoing weights (width), identity blocks (depth).}\label{tab:estimates}
\end{table}

\runin{Local interaction (H1).}
The natural estimand is positive at both scales ($\Iloc$ from \GSlocD{} to \GSlocW), and the capacity term, which includes the change of temperature at the larger scale, accounts for most or all of it ($\Ccap$ from \TSizeD{} to \GSizeW; Fig.~\ref{fig:confounds}a). At the small scale, $\Gloc=\TGammaW$ \TGammaWci{} for width and \TGammaD{} \TGammaDci{} for depth growth: H1 is not supported, also with KD before growth ($\Gloc=\TGammaKdW$ and \TGammaKdD) and for the \TFamNword{} other initializations of width growth (\TGammaFamLo{} to \TGammaFamHi). At the larger scale, $\Gloc=\GGammaW$ \GGammaWci{} and \GGammaD{} \GGammaDci: H1 is supported, with opposite signs. At both scales, $|\Gloc|<\varepsilon$ by the equivalence tests ($p\le\AllTostMax$).

\runin{Growth penalty (H2).}
For direct training of $a_1$, the distillation gain decreases with the budget at the small scale, from \TGainA{} at $b=\TBudgetA$ to \TGainE{} at $b=\TBudgetE$, and stays between \GGainLo{} and \GGainHi{} at the larger scale (Fig.~\ref{fig:confounds}b,\,c): the premise of $\Cbud>0$ in Proposition~\ref{prop:budget} holds at the small scale only. The growth penalty is positive in every condition (Table~\ref{tab:estimates}), with intervals that exclude zero. At the small scale, it is smaller under distillation: $\Iglob=\TSW$ \TSWci{} for width and \TSD{} \TSDci{} for depth growth (corrected $\TSHolmPW$). At the larger scale, $\Iglob=\GSW$ \GSWci{} (corrected $\GSHolmPW$) and \GSD{} \GSDci. H2 is supported at the small scale and, at the larger scale, for width growth only.

\runin{Growth-specific part (H3).}
At the small scale, $\Iglob$ splits into $\Cbud=\TExplW$ and $\Gglob=\TRemW$ \TRemWci{} for width, and into $\Cbud=\TExplD$ and $\Gglob=\TRemD$ \TRemDci{} for depth growth ($\Gglob'=\TRemAltW$ and \TRemAltD); $\Gglob$ is not significant after correction ($\TRemHolmPW$). At the larger scale, $\Cbud=\GExplW$ for both, with $\Gglob=\GRemW$ \GRemWci{} for width (corrected $\GRemHolmPW$; $\Gglob'=\GRemAltW$) and \GRemD{} \GRemDci{} for depth growth. H3 is supported for width growth at the larger scale only; for depth growth, $\Gglob$ has the opposite sign.

\runin{Initialization.}
At the larger scale, the \GFamNword{} other initializations of width growth behave like the default one ($\Gloc$ from \GGammaFamLo{} to \GGammaFamHi; $\Iglob$ from \GSFamLo{} to \GSFamHi, all significant after correction; $\Gglob$ from \GRemFamLo{} to \GRemFamHi, significant for \GRemFamHolmword). At the small
scale, their $\Iglob$ is significant (\TSFamLo{} to \TSFamHi) and their $\Gglob$ is not (\TRemFamLo{} to \TRemFamHi); the default initialization has the largest penalty under CE (by \TTaxCmpLo{} to \TTaxCmpHi{} points).

\section{Conclusion}\label{sec:conclusion}
We studied whether knowledge distillation mitigates the accuracy penalty of network growth through an interaction that is specific to growth. We showed that the two natural estimands of this interaction, shortly after growth and over complete runs, each combine a growth-specific term with a term due to the dependence of the distillation gain on student capacity or on training budget, and that a capacity-matched and a budget-matched control separate them. In our experiments, the capacity term accounts for most of the apparent interaction after growth, and the growth-specific term stays below one accuracy point. At matched compute, distillation reduces the growth penalty at the small scale, in part through the budget term, and at the larger scale for width growth only. Experiments that combine distillation with growth should therefore include both controls; without them, the dependence of the distillation gain on capacity and on training budget can be read as an interaction. This study is limited to residual networks on one dataset, with a single growth event and logit distillation, and its two scales differ in several settings at once. Future work will address other architectures, datasets, and growth schedules, as well as the mechanism of the growth-specific term and its differences between width and depth growth.
\looseness=-1

\begin{footnotesize}
\bibliographystyle{unsrt}
\bibliography{refs}
\end{footnotesize}

\end{document}

%% file: numbers.tex
\newcommand{\TTeacherAcc}{\ensuremath{66.20}}
\newcommand{\GTeacherAcc}{\ensuremath{76.65}}

\newcommand{\TGammaW}{\ensuremath{+0.03}}
\newcommand{\TGammaWci}{\ensuremath{[-0.43,\,+0.50]}}
\newcommand{\TNlocalW}{\ensuremath{20}}

\newcommand{\TGammaKdW}{\ensuremath{+0.24}}

\newcommand{\TSW}{\ensuremath{+0.99}}
\newcommand{\TSWci}{\ensuremath{[+0.62,\,+1.33]}}
\newcommand{\TExplW}{\ensuremath{+0.67}}

\newcommand{\TRemW}{\ensuremath{+0.32}}
\newcommand{\TRemWci}{\ensuremath{[+0.03,\,+0.62]}}

\newcommand{\TGammaD}{\ensuremath{+0.11}}
\newcommand{\TGammaDci}{\ensuremath{[-0.43,\,+0.64]}}

\newcommand{\TSizeD}{\ensuremath{+1.53}}

\newcommand{\TGammaKdD}{\ensuremath{-0.46}}

\newcommand{\TSD}{\ensuremath{+0.65}}
\newcommand{\TSDci}{\ensuremath{[+0.32,\,+0.98]}}
\newcommand{\TExplD}{\ensuremath{+0.41}}

\newcommand{\TRemD}{\ensuremath{+0.24}}
\newcommand{\TRemDci}{\ensuremath{[+0.00,\,+0.45]}}

\newcommand{\TGainA}{\ensuremath{+2.54}}

\newcommand{\TBudgetA}{\ensuremath{0.33}}

\newcommand{\TGainE}{\ensuremath{+1.04}}

\newcommand{\TBudgetE}{\ensuremath{1}}

\newcommand{\TSHolmPW}{\ensuremath{p<0.01}}

\newcommand{\TRemHolmPW}{\ensuremath{p=0.06}}

\newcommand{\TFamNword}{five}
\newcommand{\TGammaFamLo}{\ensuremath{+0.02}}
\newcommand{\TGammaFamHi}{\ensuremath{+0.35}}

\newcommand{\TSFamLo}{\ensuremath{+0.39}}
\newcommand{\TSFamHi}{\ensuremath{+0.58}}

\newcommand{\TRemFamLo}{\ensuremath{+0.06}}
\newcommand{\TRemFamHi}{\ensuremath{+0.25}}

\newcommand{\TTaxCmpLo}{\ensuremath{0.41}}
\newcommand{\TTaxCmpHi}{\ensuremath{0.80}}

\newcommand{\TRemAltW}{\ensuremath{+0.60}}

\newcommand{\TRemAltD}{\ensuremath{+0.55}}

\newcommand{\GGammaW}{\ensuremath{+0.30}}
\newcommand{\GGammaWci}{\ensuremath{[+0.08,\,+0.52]}}

\newcommand{\GSlocW}{\ensuremath{+2.23}}

\newcommand{\GSizeW}{\ensuremath{+1.92}}

\newcommand{\GSW}{\ensuremath{+0.29}}
\newcommand{\GSWci}{\ensuremath{[+0.05,\,+0.50]}}
\newcommand{\GExplW}{\ensuremath{+0.04}}

\newcommand{\GRemW}{\ensuremath{+0.25}}
\newcommand{\GRemWci}{\ensuremath{[+0.04,\,+0.44]}}

\newcommand{\GGammaD}{\ensuremath{-0.72}}
\newcommand{\GGammaDci}{\ensuremath{[-0.96,\,-0.48]}}

\newcommand{\GSlocD}{\ensuremath{+1.14}}

\newcommand{\GSD}{\ensuremath{-0.20}}
\newcommand{\GSDci}{\ensuremath{[-0.45,\,+0.01]}}

\newcommand{\GRemD}{\ensuremath{-0.25}}
\newcommand{\GRemDci}{\ensuremath{[-0.51,\,+0.01]}}

\newcommand{\GGainLo}{\ensuremath{+1.73}}
\newcommand{\GGainHi}{\ensuremath{+1.87}}

\newcommand{\GSHolmPW}{\ensuremath{p=0.04}}

\newcommand{\GRemHolmPW}{\ensuremath{p=0.04}}

\newcommand{\GFamNword}{four}
\newcommand{\GGammaFamLo}{\ensuremath{+0.24}}
\newcommand{\GGammaFamHi}{\ensuremath{+0.34}}

\newcommand{\GSFamLo}{\ensuremath{+0.29}}
\newcommand{\GSFamHi}{\ensuremath{+0.46}}

\newcommand{\GRemFamLo}{\ensuremath{+0.24}}
\newcommand{\GRemFamHi}{\ensuremath{+0.41}}

\newcommand{\GRemFamHolmword}{two}

\newcommand{\GRemAltW}{\ensuremath{+0.28}}

\newcommand{\AllTostMax}{\ensuremath{0.02}}



%% file: table1.tex
\footnotesize
\setlength{\tabcolsep}{3.4pt}
\begin{tabular}{@{}lcccccc@{}}
\toprule
 & $\Gamma_{\mathrm{loc}}$ [95\,\% CI] & $\pi_{\mathrm{CE}}$ & $\pi_{\mathrm{KD}}$ & $I_{\mathrm{glob}}$ & $C_{\mathrm{bud}}$ & $\Gamma_{\mathrm{glob}}$ [95\,\% CI] \\
\midrule
Small scale, width & $+0.03\;[-0.43,\,+0.50]$ & $1.68$ & $0.69$ & $+0.99$ & $+0.67$ & $+0.32\;[+0.03,\,+0.62]$ \\
Small scale, depth & $+0.11\;[-0.43,\,+0.64]$ & $1.15$ & $0.49$ & $+0.65$ & $+0.41$ & $+0.24\;[+0.00,\,+0.45]$ \\
\midrule
Larger scale, width & $+0.30\;[+0.08,\,+0.52]$ & $0.59$ & $0.29$ & $+0.29$ & $+0.04$ & $+0.25\;[+0.04,\,+0.44]$ \\
Larger scale, depth & $-0.72\;[-0.96,\,-0.48]$ & $0.64$ & $0.84$ & $-0.20$ & $+0.04$ & $-0.25\;[-0.51,\,+0.01]$ \\
\bottomrule
\end{tabular}